%% file: arxiv.tex
\pdfoutput=1
\documentclass{article}
\usepackage{ijcai27}

\usepackage{times}
\usepackage{soul}
\usepackage{url}
\usepackage[hidelinks]{hyperref}
\usepackage[utf8]{inputenc}
\usepackage[small]{caption}
\usepackage{graphicx}
\usepackage{amsmath}
\usepackage{amsthm}
\usepackage{booktabs}
\usepackage{xcolor}
\usepackage{colortbl}
\definecolor{oursrow}{RGB}{232,241,252}
\definecolor{okgreen}{RGB}{30,140,90}
\definecolor{secondblue}{RGB}{37,99,200}
\newcommand{\second}[1]{\textcolor{secondblue}{#1}}
\definecolor{refgrey}{RGB}{110,110,110}
\definecolor{gapcol}{RGB}{240,240,238}
\definecolor{warnorange}{RGB}{200,115,0}
\usepackage{array}
\usepackage{amssymb}
\definecolor{bestred}{RGB}{200,30,30}
\definecolor{codepink}{RGB}{214,51,132}
\newcommand{\best}[1]{\textcolor{bestred}{\textbf{#1}}}
\usepackage{algorithm}
\usepackage{algorithmic}

\title{Weight-Space Programming for Super-Resolution\\under Unknown Imaging Degradations}

\input{authors_arxiv}

\newcommand{\dB}{\,dB}

\newcommand{\MainDiagTab}{Table~\ref{tab:diag}}
\newcommand{\MainCostFig}{Figure~\ref{fig:cost}}
\newcommand{\CodeAvail}{Code will be released at {\def\UrlFont{\rmfamily\itshape\color{codepink}}\url{https://github.com/lizhuangzi/WSPSR}}.}

\begin{document}

\maketitle

\input{body}

\bibliographystyle{named}
\bibliography{refs}

\input{useofai}

\clearpage
\appendix
\renewcommand{\thesection}{\Alph{section}}
\setcounter{table}{0}\setcounter{figure}{0}
\renewcommand{\thetable}{S\arabic{table}}
\renewcommand{\thefigure}{S\arabic{figure}}
\renewcommand{\dbltopfraction}{0.92}\setcounter{dbltopnumber}{5}\setcounter{totalnumber}{8}\renewcommand{\textfraction}{0.05}\renewcommand{\dblfloatpagefraction}{0.75}\renewcommand{\topfraction}{0.9}\renewcommand{\floatpagefraction}{0.75}
\onecolumn
\makeatletter
\renewenvironment{table*}[1][t]{\@float{table}[!htb]}{\end@float}
\renewenvironment{table}[1][t]{\@float{table}[!htb]}{\end@float}
\renewenvironment{figure*}[1][t]{\@float{figure}[!htb]}{\end@float}
\makeatother
\renewcommand{\topfraction}{0.95}\renewcommand{\bottomfraction}{0.9}\renewcommand{\textfraction}{0.03}\renewcommand{\floatpagefraction}{0.8}\setcounter{topnumber}{6}\setcounter{bottomnumber}{6}\setcounter{totalnumber}{12}
\input{appendix_body}

\end{document}

%% file: authors_arxiv.tex
\author{
Zhuangzi Li$^1$
\and
Xu Gong$^2$
\affiliations
$^1$Nanyang Technological University, Singapore\\
$^2$JinZhou Electric Power Supply Company, State Grid Liaoning Electric Power Co., Ltd.
\emails
zhuangzi.li@ntu.edu.sg,
vidargong@gmail.com
}

%% file: body.tex
\begin{abstract}
Blind super-resolution requires restoring low-resolution images produced by unknown degradations. Conventional approaches build robustness during training by fitting a single set of weights to a broad distribution of degradations. This robustness has a price, paid in particular on clean bicubic input, while the model's internal assumptions about a degradation remain largely opaque. In this work, we investigate an alternative paradigm, weight-space programming, where a large language model (GPT-6.2 Astra in our experiments) adapts an already deployed network by modifying its parameters. Given a small set of unpaired low-resolution images from an unknown source, the LLM writes a single weight-space program comprising three components: a diagnosis that expresses the source's imaging pipeline as executable code, a weight edit that updates a bicubic-trained network based on that diagnosis, and an internal check that verifies the outcome. The loss on clean input is explicitly bounded, and because the diagnosis is written as code, it can be inspected, executed independently, and measured against the true pipeline. Across ten imaging pipelines, the edited models adapt to the target source at an average clean-input cost under 0.5\dB—compared with roughly 2.5\dB\ for blind networks sharing the same architecture—while matching or outperforming the strongest of six blind baselines on unknown blur kernels and higher-order degradations. The effectiveness of an edit tracks diagnostic accuracy, which currently remains unreliable for colour-processing stages. \CodeAvail
\end{abstract}

\section{Introduction}

\begin{figure}[t]
\centering
\includegraphics[width=\columnwidth]{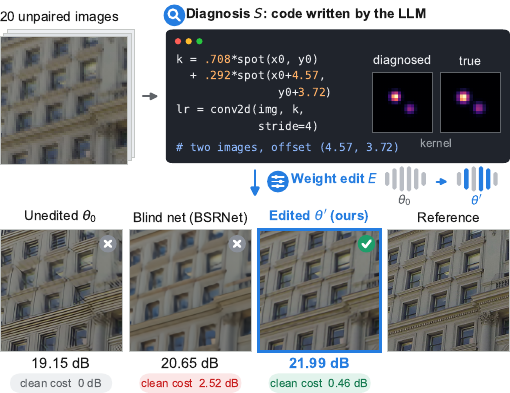}
\caption{One session on a double-image kernel pipeline. From 20 unpaired low-resolution images, the LLM authors a code diagnosis (abridged; its kernel is shown next to the true one) and edits the weights accordingly. Beneath each output: full-image PSNR-Y and the clean cost of this session (session means in Table~\ref{tab:main}). The image has the session's lower-quartile gain; the crop was chosen for display. BSRNet is the strongest of six blind baselines here. Markers: whether the ghost image is removed.}
\label{fig:teaser}
\end{figure}

In blind super-resolution (SR), the imaging degradation behind a low-resolution observation is unknown. Models trained on bicubic downscaling break down as soon as the blur, noise, or compression departs from that assumption. Three paradigms dominate existing work: estimating a blur kernel to condition the restoration~\cite{luo2020dan,luo2022dcls}, training on a wide random family of degradations~\cite{zhang2021bsrgan,wang2021realesrgan}, and learning a degradation embedding from the input~\cite{wang2021dasr}. All three encode the adaptation into a single static set of trained weights.

This has three drawbacks. First, robustness has a price: in our evaluation, BSRNet and Real-ESRNet lose roughly 2.5\dB\ on clean bicubic images relative to a network of the same architecture trained for bicubic input. Second, what the model infers about the degradation stays largely implicit. At best, a fixed-form blur kernel can be extracted, whereas noise, compression, and colour transformations remain hidden; the assumption cannot be audited as a whole. Third, the set of supported degradations is frozen once training ends: on a pipeline with a tone curve, none of six blind baselines gains more than 0.18\dB. All three stem from one design choice: adaptation happens during training, for all sources at once.

Recent research on weight-space programming points toward a different mechanism. Given a trained network's parameters and tools to inspect them, an LLM can author parameter updates that modify model behaviour~\cite{takehi2026wsp,ahmed2026audit}, and benchmarks have begun to evaluate this ability~\cite{sharifi2026webench,faro2026bench}. Such editing adapts existing weights after deployment, for a single source. Two reports explore it for image restoration: one adjusts diffusion-based SR models for perceptual quality~\cite{zheng2026perceptual}, another states untested conjectures for restoration diffusion models~\cite{zheng2026conjectures}. Neither addresses unknown degradations.

We ask: \emph{can weight-space programming solve blind super-resolution?} Figure~\ref{fig:teaser} depicts a concrete example. An LLM is given a bicubic-trained SR network and 20 low-resolution images from a source with an unknown imaging pipeline, without high-resolution references or paired data. It must output weights for the same architecture that perform better on that source. The problem is blind because neither the degradation nor paired supervision is supplied. It differs from single-image zero-shot SR because the 20 images serve as a reference for the adaptation that blind models do not receive; we therefore compare methods within groups of equal information.

\begin{figure*}[t]
\centering
\includegraphics[width=0.94\textwidth]{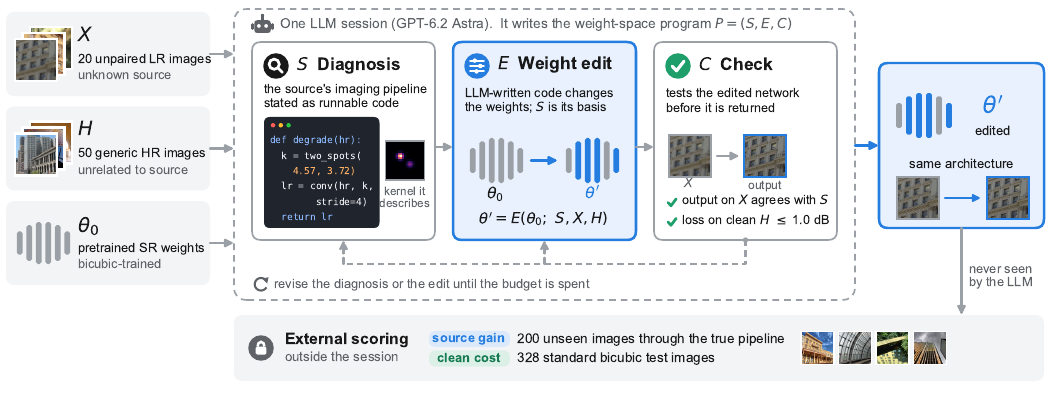}
\caption{Overview of a weight-space program for blind SR. In one session the LLM authors a pipeline diagnosis $S$, a weight edit $E$ based on $S$, and a check $C$ that may trigger revisions to either. Evaluation takes place outside the session. Crops are from the session in Figure~\ref{fig:teaser}.}
\label{fig:overview}
\end{figure*}

Our solution is a three-part weight-space program (Figure~\ref{fig:overview}). A \emph{diagnosis} characterises the source's imaging pipeline, primarily as an executable degradation program. A \emph{weight edit} updates the network parameters on the basis of that diagnosis. A \emph{check} validates the resulting model. Unlike approaches that learn a degradation model and train a new network~\cite{bulat2018learn}, our diagnosis is readable code and our edit modifies deployed weights. Correcting the input rather than the weights is insufficient: an input colour mapping fitted from the same diagnosis yields almost no improvement on the kernel and higher-order pipelines (Table~\ref{tab:parts}).

The answer to our question is a qualified yes. Because the diagnosis of colour steps remains unreliable, the third drawback is only partially overcome: on two of four pipelines outside the standard degradation families, the edited model trails a blind baseline. Per-source adaptation also costs roughly 26\,M tokens and two hours of an LLM session. Our main contributions are:
\begin{itemize}
\item \textbf{Framework.} To the best of our knowledge, we introduce the first weight-space programming framework for blind SR. Diagnosis and weight edit are coupled in a single program that outputs updated weights; the diagnosis can be inspected, run independently, and compared with the true pipeline.
\item \textbf{Drivers of edit quality.} Across ten pipelines, edit performance tracks diagnostic accuracy. A fixed self-supervised routine on the same 20 images, without a diagnosis, gains between $-0.80$ and $+0.34$\dB. On seven pipelines, a fixed edit recipe with the LLM's diagnosis lands within 0.35\dB\ of the same recipe with the true pipeline.
\item \textbf{Adaptation without forgetting.} The average clean-input cost is 0.13 to 0.49\dB\ on all ten pipelines, well below architecturally matched blind networks, while the source gain matches or surpasses the strongest blind baseline on all six pipelines with unknown blur kernels and higher-order degradations.
\end{itemize}

\section{Related Work}

\textbf{Blind super-resolution.} Multi-degradation SR networks accept the blur kernel and noise level as auxiliary inputs~\cite{zhang2018srmd}. Kernel-estimation approaches infer the kernel from the input image via an internal GAN, iterative refinement, or alternating estimation and restoration~\cite{bellkligler2019kernelgan,gu2019ikc,luo2020dan,luo2022dcls}. DASR substitutes explicit kernels with a learned degradation representation~\cite{wang2021dasr}, while CDFormer predicts this representation using a diffusion process~\cite{liu2024cdformer}. Another line trains networks on random chains of blur, noise, resizing, and compression~\cite{zhang2021bsrgan,wang2021realesrgan}. Recent real-world SR methods use diffusion priors for perceptual quality~\cite{wang2024stablesr,yue2023resshift,wu2024seesr}; we omit them because our evaluation targets fidelity. At most, these paradigms surface a restricted-form kernel or an opaque feature vector: noise, compression, and colour operations are never stated as an executable pipeline. We instead adapt deployed weights for one source and compare against six released blind networks.

\textbf{Unpaired and test-time adaptation.} Prior work learns domain-specific degradations from unpaired images to synthesise training pairs for a new SR model~\cite{bulat2018learn,yuan2018cincgan}. Closest to our diagnosis, Ji \emph{et al.}~\shortcite{ji2020realsr} estimate blur kernels and collect noise patches from the target images. These approaches represent the degradation as a generator or a pool of kernels and patches, train a new network, and place no bound on the loss on clean input. ZSSR trains on the test image itself~\cite{shocher2018zssr}, and MZSR meta-learns an initialisation for few-step single-image adaptation~\cite{soh2020mzsr}. Closest to our setting, and compared directly, is SRTTA, which adapts a pre-trained network at test time~\cite{wang2021tent} guided by a degradation classifier~\cite{deng2023srtta}. Its degradation categories are fixed by that classifier, whereas our diagnosis is code written for each source.

\textbf{Adaptation and forgetting.} Updating parameters for a new domain typically impairs performance on the original one. Continual learning mitigates this by distilling the outputs of the prior model~\cite{li2016lwf} or regularising updates to parameters critical for the original task~\cite{kirkpatrick2017ewc}. In SR, SRTTA uses Fisher information to freeze the weights that matter most for clean inputs~\cite{deng2023srtta}. We make clean-input retention a task constraint, reported for all methods; where our edits distil the original network, that choice is the LLM's.

\textbf{Weight-space programming.} Model editing alters selected parameters to modify specific behaviours~\cite{meng2022rome,ilharco2023task}. Weight-space programming lets an LLM author such edits~\cite{takehi2026wsp,ropinski2026ert,ahmed2026audit}; a forward-only formulation without an LLM~\cite{yao2026fwsp} and two benchmarks~\cite{sharifi2026webench,faro2026bench} followed. None of these address super-resolution. The two restoration reports~\cite{zheng2026perceptual,zheng2026conjectures} neither tackle unknown degradations nor have the LLM write a degradation model. Here the LLM writes both a diagnosis and an edit, and the metrics a session reports about itself are discarded.

\section{Blind SR as a Weight-Space Program}

\subsection{Problem Setting}

We are given the weights $\theta_0$ of an SR network trained on bicubic downscaling, a set $X$ of 20 low-resolution images from a source with an unknown imaging pipeline, a set $H$ of 50 generic high-resolution images unrelated to that source, and a GPU budget of 3{,}600\,s. No high-resolution counterparts of $X$ are available. The output is a set of parameters $\theta'$ for the same architecture, without added layers, pre-processing modules, or an auxiliary network. Let $f_\theta$ denote the SR network, $D$ the unknown source pipeline mapping a high-resolution image $y$ to its low-resolution observation $D(y)$, and $B$ standard bicubic downscaling.

Two metrics characterise a result. With $\psi_\theta(x,y)$ the luminance-channel PSNR (PSNR-Y) of $f_\theta(x)$ against $y$, the \emph{source gain} is the average improvement over $\theta_0$ on a held-out set $T_s$ of 200 images processed by the true pipeline,
\begin{equation}
G(\theta') = \frac{1}{|T_s|}\sum_{y\in T_s}\big[\psi_{\theta'}(D(y),y)-\psi_{\theta_0}(D(y),y)\big],
\label{eq:gain}
\end{equation}
and the \emph{clean cost} is the average drop relative to $\theta_0$ on a set $T_c$ of 328 standard test images under bicubic downscaling,
\begin{equation}
\Delta(\theta') = \frac{1}{|T_c|}\sum_{y\in T_c}\big[\psi_{\theta_0}(B(y),y)-\psi_{\theta'}(B(y),y)\big].
\label{eq:cost}
\end{equation}

The resulting optimisation problem is
\begin{equation}
\max_{\theta'}\; G(\theta') \quad \text{subject to} \quad \Delta(\theta') \le \varepsilon, \qquad \varepsilon = 1.0~\text{dB},
\label{eq:task}
\end{equation}
where the solver cannot query $G$ or $\Delta$ because $D$, $T_s$, and $T_c$ are withheld. The constraint is integral to the scenario: a deployed model receives both standard inputs and images from the new source without knowing an image's provenance, so a single parameter set must serve both. The threshold of 1.0\dB\ was fixed beforehand and given to the LLM in the task prompt. The target is the reference rendering: any colour or tonal shift introduced by the pipeline must be inverted by the network.

\subsection{The Weight-Space Program}

We formalise a weight-space program as a triple $P=(S,E,C)$ whose execution produces
\begin{equation}
\theta' = E(\theta_0;\, S, X, H).
\end{equation}
The diagnosis $S$ describes the source's imaging pipeline by contrasting $X$ with $H$; the edit $E$ is code that takes $\theta_0$ and $S$ and yields $\theta'$; and the check $C$ is the LLM's own verification that $S$ matches $X$, that $\theta'$ behaves as intended on $X$, and that the loss on bicubic versions of $H$ stays within the constraint. The central object is $E$, whose output is the updated weights; $S$ informs the edit and $C$ validates it. The three are parts of one program rather than a one-way pipeline: $E$ invokes $S$, and the prompt instructs the LLM to revise $S$ and re-edit whenever $C$ uncovers a discrepancy.

The diagnosis can take two forms. In the \emph{forward} form it is an executable degradation function \texttt{degrade(hr)} that maps a high-resolution image to a low-resolution image resembling the source; we denote its mapping by $D_S$. In the \emph{inverse} form it is a correction applied to $X$, which the edit then distils into the weights. We treat the forward form as primary for three reasons that the experiments test: it synthesises paired supervision from $H$ (Section~\ref{sec:what}), it runs without the SR network, so each step can be audited against the true pipeline (Table~\ref{tab:diag}), and it can be reused on another network (Section~\ref{sec:transfer}).

Under this formulation, our main comparisons are substitutions of $S$ or $E$ (Table~\ref{tab:arms}; labels as in Table~\ref{tab:parts}, and the scripted \emph{fixed recipe} is defined in Section~\ref{sec:setup}).
\begin{table}[t]
\centering
\small
\begin{tabular}{@{}lll@{}}
\toprule
Arm & $S$ & $E$ \\
\midrule
Ours & LLM, forward & LLM \\
$S$: true pipeline & true pipeline & fixed recipe \\
$S$: not forward & LLM, inverse & LLM \\
$E$: fixed recipe & LLM, forward & fixed recipe \\
No $S$, fixed $E$ & none & fixed recipe \\
$S$ only, no $E$ & LLM, forward & none (input map) \\
Blind SR network & training family & none \\
\bottomrule
\end{tabular}
\caption{The arms we compare, written as substitutions of the diagnosis $S$ and the edit $E$ in the program.}
\label{tab:arms}
\end{table}

\textbf{Checkability.} Because $S$ is standalone code rather than an internal activation, it can be read, run independently, and validated against the statistics of $X$, so a faulty step can be identified. When the true pipeline is known, diagnostic accuracy can be quantified via \emph{fidelity}:
\begin{equation}
F(S) = \frac{1}{|T_f|}\sum_{y\in T_f}\mathrm{PSNR}\big(D_S(y),\,D(y)\big)
\label{eq:fid}
\end{equation}
evaluated on the 100 images $T_f$ of BSD100 (analysed in Section~\ref{sec:what}). The in-session check $C$ accesses only $X$ and $H$ and is therefore a proxy. All metrics in this paper are computed externally on withheld test sets; figures reported by a session are ignored. We do not claim that checkability implies higher diagnostic accuracy.

\subsection{How the LLM Writes the Program}

In one session with one budget, the LLM compares statistics of $X$ with those of bicubic reductions of $H$, authors a diagnosis, writes and runs a weight edit, runs its checks, and iterates on either component until the budget is spent. It is supplied with a task specification, a module of optional helpers (image I/O, network loading, statistics, a fine-tuning wrapper, and least-squares routines), and a GPU job-submission interface. The prompt mandates the three components and the outputs; the design of each component is left to the LLM, which returns $\theta'$, the degradation program, the editing code, and a written summary.

No editing mechanism is prescribed: gradient updates, custom losses and data mixtures, closed-form solutions, and direct parameter assignments are all permitted. In all 26 scored sessions, however, every edit fine-tunes all layers on a mixture of diagnosis-synthesised pairs and clean bicubic pairs. None writes individual weight values; the closest step is a closed-form solve (below). Initialised at $\theta_0$, each edit minimises an objective of the form
\begin{equation}
\mathcal{L}(\theta) = \sum_{h\in H}\ell\big(f_\theta(D_S(h)),h\big) + \lambda\sum_{h\in H}\ell\big(f_\theta(B(h)),t(h)\big),
\label{eq:loss}
\end{equation}
where the clean-input target $t(h)$ is the image $h$, the original network's prediction $f_{\theta_0}(B(h))$, or a blend of both, and the loss $\ell$, the weight $\lambda$, and the schedule are selected by the LLM. Seven sessions use another forward model in an early phase or for a fraction of the pairs, and 15 add loss terms computed on $X$. Nineteen append a closed-form ridge solve on the final convolutional layer; 23 distil $\theta_0$'s clean-input predictions; 22 accept a checkpoint only when the loss on held-out clean images stays within a self-imposed margin of 0.52 to 0.78\dB—tighter than the task's 1.0\dB\ cap; and six interpolate the trained parameters $\hat\theta$ back toward $\theta_0$,
\begin{equation}
\theta_\alpha = \theta_0 + \alpha\,(\hat\theta-\theta_0), \qquad \alpha\in[0,1],
\label{eq:interp}
\end{equation}
primarily as a fallback when that margin check fails.

\section{Experiments}

\subsection{Setup}
\label{sec:setup}

\textbf{Network, data, LLM.} $\theta_0$ is the $\times 4$ PSNR-oriented RRDB network~\cite{wang2018esrgan} (16.7\,M parameters). $H$ and the originals of $X$ are disjoint subsets of the DIV2K validation split. Source gain is evaluated on BSD100 and Urban100 (200 images), clean cost on those two plus Manga109, Set5, and Set14 (328 images). All sessions run GPT-6.2 Astra with command-line tools and take roughly two hours and 26\,M input tokens.

\textbf{Pipelines.} We construct ten pipelines in three groups, sampling all parameters once from a fixed random seed without tuning. Group~K lies inside the kernel family of blind SR: an anisotropic Gaussian, a defocus disk, and a double-image kernel. Group~H spans higher-order degradations: blur plus JPEG, blur plus noise, and blur with both. Group~O appends an operation outside both families after a blur: Adobe RGB data decoded as sRGB, a wrong YCbCr matrix, a white-balance shift, and an S-shaped tone curve. We found a design limitation in group~O afterwards: the three colour operations affect PSNR-Y only slightly, leaving the tone curve as the sole strong test outside the families.

\textbf{Protocol.} Thirty sessions were scheduled (two or three per pipeline); 26 ran to completion and are all scored, and four were cut off by the token quota and are excluded. The rules for reading every table were fixed before any numbers were viewed; gaps within 0.15\dB\ count as tied. Table~\ref{tab:main} has three blocks: baselines using no source images, methods using the same 20 source images, and a reference given the true pipeline. It reports per-pipeline session averages, whereas Figure~\ref{fig:cost} and the transfer study use a single session per pipeline. The \emph{fixed recipe} used in several arms is a scripted search over fine-tuning runs on pairs generated by a degradation program, selecting the best configuration on validation data under the clean-cost bound.

\begin{table*}[t]
\centering
\small
\setlength{\tabcolsep}{4.2pt}
\input{tab1}
\caption{Source gain $\Delta$PSNR-Y (dB) relative to the unedited network on ten pipelines, and clean cost (dB, range across pipelines). A method's PSNR-Y is the top row plus its entry; PSNR-Y, SSIM, and LPIPS tables are in the appendix. ``Ours'' averages two or three sessions. Red: best among methods without knowledge of the true pipeline; blue: second best. The reference row is not an upper bound.}
\label{tab:main}
\end{table*}

\subsection{Comparison with Blind SR and with Methods Using the Same Images}

\textbf{Kernels and higher-order degradations.} On the six pipelines of groups K and H, our edited models never fall below the strongest of six blind baselines beyond the 0.15\dB\ margin: they win on three and tie on three. In group~K the gains are 1.05 vs.\ 0.61, 1.49 vs.\ 1.18, and 4.02 vs.\ 1.20\dB. In group~H all three are tied (1.26 vs.\ 1.25, 1.66 vs.\ 1.75, and 0.92 vs.\ 0.88\dB); these degradations lie inside the training distributions of the competing networks. Paired bootstrap intervals over test images (appendix) exclude zero on the three pipelines where we win. On blur with noise, the $-0.10$\dB\ gap to CDFormer is within the margin, although its interval lies below zero.

\textbf{Outside the families.} In group~O the edited network beats the best blind baseline on two pipelines and trails on two. Two rules fixed in advance, winning on at least three pipelines and doing so again after a global colour alignment of the outputs, are therefore not met. The tone curve is the clearest positive result, 4.03 vs.\ 0.18\dB; roughly 2.5\dB\ of it is global tonal correction, and after colour alignment the gain remains 1.55 vs.\ 0.63\dB. The improvement on the wrong-matrix pipeline comes from deblurring, not from correcting the colour matrix (Table~\ref{tab:diag}), so it is no evidence of adaptation outside the families. On Adobe RGB and white balance our edits underperform. On three additional pipelines with local luminance operations (two sessions each, appendix), the edited models surpass the best blind baseline on two and tie on one.

\textbf{Methods using the same 20 images.} Self-supervised fine-tuning on the 20 images does not help, whether initialised from $\theta_0$ or from BSRNet (appendix; our edit beats the latter on at least nine pipelines). SRTTA, even when the best of four variants per pipeline is picked on the test set, gains at most 0.81\dB; our method outperforms it on nine pipelines, and its 20-image variants breach the clean-cost cap on three. On the three kernel pipelines its classifier labels 11 to 19 of the 20 source images as not degraded. Swapping our diagnosis for a DCLS-estimated kernel under the same fixed recipe gives lower gains on all six pipelines of groups K and H and higher gains on two of four in group~O, so the rule fixed for all ten is not met. Two caveats: SRTTA is our port to RRDB with its published hyperparameters, and the DCLS estimator was trained for Gaussian kernels.

\begin{figure}[t]
\centering
\includegraphics[width=\columnwidth]{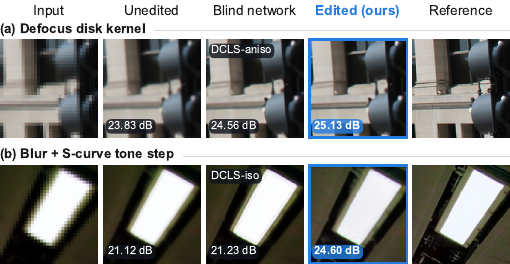}
\caption{Crops for two pipelines with full-image PSNR-Y. Shown is the test image with the median per-image gain, cropped to the $128\times128$ region with the largest luminance deviation in the reference; both criteria were fixed before any output was inspected. All ten pipelines are in the appendix.}
\label{fig:visual}
\end{figure}

\textbf{Visual comparison.} On the defocus disk (Figure~\ref{fig:visual}), the edited model is crisper than the unedited network and the kernel-estimating baseline, by 1.3 and 0.6\dB\ on this image. On the double-image kernel (Figure~\ref{fig:teaser}), only the edited network removes the ghost image.

\subsection{Adaptation without Forgetting}

\begin{figure}[t]
\centering
\includegraphics[width=\columnwidth]{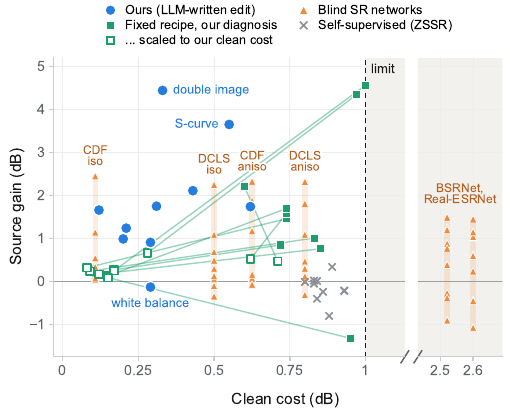}
\caption{Source gain against clean cost, one marker per method and pipeline (CDF: CDFormer). The cost axis is broken, and the shaded region lies beyond the 1.0\dB\ limit. Segments link the fixed recipe with our diagnosis to the same weights interpolated back to our clean cost. Our markers are the single session per pipeline used in that comparison.}
\label{fig:cost}
\end{figure}

\textbf{The cost.} Averaged per pipeline, the clean cost of our edited models is 0.13 to 0.49\dB\ on all ten pipelines (single sessions: 0.05 to 0.62\dB), which satisfies the rule fixed in advance of at most 1.0\dB\ on at least nine. BSRNet and Real-ESRNet, which share $\theta_0$'s architecture, cost 2.52 and 2.60\dB; the DCLS variants cost 0.50 and 0.80\dB\ and the CDFormer variants 0.11 and 0.63\dB. Our edits thus forget far less than the architecturally matched baselines, though the isotropic CDFormer costs less than our edits.

\textbf{Where the low cost comes from.} With the same diagnosis and limit, the fixed recipe costs 0.63 to 1.07\dB, more than the LLM's edit on all ten pipelines, while its source gain is higher on one, tied on five, and lower on four. Low forgetting therefore stems from how the LLM constructs its edit.

\textbf{Equal cost.} To compare at matched forgetting, we interpolate the fixed-recipe weights back toward $\theta_0$ via Eq.~(\ref{eq:interp}) until their validation clean cost no longer exceeds that of our session (Figure~\ref{fig:cost}). The fixed recipe's gain then drops to 0.1--0.7\dB, whereas the LLM's edit keeps 0.9--4.4\dB\ on nine pipelines; only on white balance, where the diagnosis is wrong, does the smaller update lose less.

\subsection{What Determines the Edit}
\label{sec:what}

\begin{table}[t]
\centering
\footnotesize
\setlength{\tabcolsep}{1.6pt}
\begin{tabular}{@{}l rr rr rr c@{}}
\toprule
 & \multicolumn{2}{c}{K} & \multicolumn{2}{c}{H} & \multicolumn{2}{c}{O} & Clean \\
\cmidrule(lr){2-3}\cmidrule(lr){4-5}\cmidrule(lr){6-7}
Program & min & max & min & max & min & max & cost \\
\midrule
\rowcolor{oursrow}\textbf{Ours} & \textbf{1.05} & \textbf{4.02} & \textbf{0.92} & \textbf{1.66} & $-$0.99 & 4.03 & 0.13--0.49 \\
$S$: true pipeline$^\dagger$ & 1.04 & 5.01 & 0.83 & 1.63 & 0.37 & 4.82 & 0.60--0.88 \\
$S$: not forward$^\ddagger$ & 0.43 & 1.23 & $-$1.21 & 1.16 & \textbf{0.19} & 3.78 & \textbf{0.11--0.30} \\
$E$: fixed recipe & 0.98 & 3.93 & 0.78 & 1.55 & $-$2.08 & \textbf{4.54} & 0.63--1.07 \\
No $S$, fixed $E$ & $-$0.24 & 0.34 & $-$0.80 & $-$0.21 & $-$0.40 & 0.02 & 0.80--0.93 \\
$S$ only, no $E$ & 0.00 & 0.00 & $-$0.01 & 0.06 & $-$3.16 & 2.77 & 0.00--5.67 \\
\bottomrule
\end{tabular}
\caption{Drivers of edit effectiveness: minimum and maximum source gain (dB) per pipeline group when one component of the program is substituted. $^\dagger$Uses the fixed recipe. $^\ddagger$Single session per pipeline. ``No $S$'': self-supervised fine-tuning. ``$S$ only'': an input colour mapping fitted from our diagnosis, before the unedited network. Bold: best among weight-editing programs without the true pipeline.}
\label{tab:parts}
\end{table}

\begin{table*}[t]
\centering
\footnotesize
\setlength{\tabcolsep}{4pt}
\newcommand{\ok}{\textcolor{okgreen}{$\checkmark$}\ }
\newcommand{\no}{\textcolor{bestred}{$\times$}\ }
\newcommand{\bad}[1]{\textcolor{bestred}{#1}}
\begin{tabular}{@{}l >{\raggedright\arraybackslash}p{0.27\textwidth} >{\raggedright\arraybackslash}p{0.28\textwidth} >{\raggedright\arraybackslash}p{0.15\textwidth} r@{\ }l@{}}
\toprule
Pipeline & True pipeline & LLM's diagnosis & Verdict & \multicolumn{2}{c}{Fidelity (dB)} \\
\midrule
Anisotropic kernel & Gaussian, widths 2.10/1.39 at 24.6$^\circ$ & Gaussian, widths 2.05/1.40 at 26.5$^\circ$ & \ok correct & 57.8 & (37.7) \\
Double image & two lobes 5.79\,px apart at 35.1$^\circ$, weights 0.70/0.30, width 1.08 & two lobes 5.89\,px apart at 39.1$^\circ$, weights 0.71/0.29, \textcolor{warnorange}{width 0.97} & \textcolor{warnorange}{$\sim$\ lobes too narrow} & 38.8 & (28.0) \\
Blur+noise+JPEG & vertical blur, noise 6.86, JPEG quality 61 & vertically elongated blur, noise 7.0, JPEG quality 61 & \ok all three steps & 30.8 & (28.8) \\
S-curve & blur 2.43, curve $x^a/(x^a+(1-x)^a)$, $a=1.65$ & blur 2.38, S-shaped curve of another form & \ok correct & 40.9 & (22.2) \\
\addlinespace[2pt]
Wrong matrix & blur 2.67/1.69 at 76.9$^\circ$; colour matrix & blur 2.38/1.2 at 78$^\circ$; \bad{no colour step} & \no \bad{colour missed} & 42.9 & (32.6) \\
White balance & disk blur 2.76; gains 0.919/1.105 & \bad{no blur}; gains 0.914/1.085; \bad{power 1.13} & \no \bad{blur missed,\newline\phantom{$\times$\ }step added} & 27.5 & (28.7) \\
\bottomrule
\end{tabular}
\caption{The highest-fidelity LLM diagnosis against the true pipeline for six pipelines; discrepancies in colour. Fidelity follows Eq.~\eqref{eq:fid}; plain bicubic downscaling in parentheses. With noise, fidelity has a ceiling: the true pipeline with another noise seed reaches 31.0\dB. All 26 programs are in the appendix.}
\label{tab:diag}
\end{table*}

\begin{figure}[t]
\centering
\includegraphics[width=0.9\columnwidth]{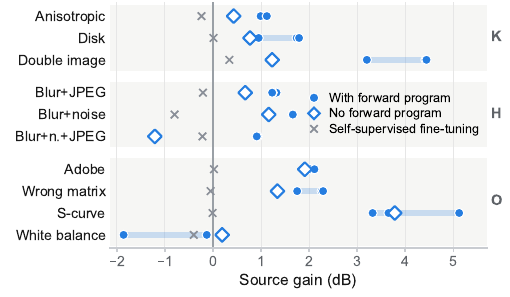}
\caption{Ablation without a forward program: source gain of the single session per pipeline barred from simulating the source, of the forward-program sessions (bars span them), and of self-supervised fine-tuning. Numbers are in the appendix.}
\label{fig:noforward}
\end{figure}

The effectiveness of a weight edit follows the accuracy of its diagnosis. We support this with two interventions on the diagnosis, a code audit, and an ablation (Table~\ref{tab:parts}, Figure~\ref{fig:noforward}). As a baseline, editing without a diagnosis is ineffective: a fixed self-supervised routine on the 20 images gains between $-0.80$ and $+0.34$\dB.

\textbf{Intervention 1: the true pipeline as diagnosis.} Substituting the true pipeline for the LLM's diagnosis with the edit held fixed quantifies the headroom lost to diagnostic error. On seven pipelines this gap is only 0.05 to 0.35\dB\ (computed before rounding). The three outliers are double image (1.08\dB), Adobe RGB (1.17\dB), and white balance (2.45\dB).

\textbf{Observation: reading the diagnoses.} We inspected all 26 degradation programs step by step against the true pipelines (Table~\ref{tab:diag}). The LLM reliably recovers kernel shape and orientation, JPEG quality (exact in all five relevant sessions), noise level, and the tone curve. The three outliers above correspond to diagnostic flaws: the double-image lobes are too narrow, the Adobe RGB gamut shift is approximated as a chroma scaling, and the white-balance diagnosis contains a step that does not exist. The wrong-matrix colour step is missed in all three sessions. Within each pipeline, the session with the highest fidelity has the top source gain or is within 0.15\dB\ of it, and over all 26 sessions the rank correlation between fidelity and gain is 0.51; with two or three sessions per pipeline this is a description, not a test.

\textbf{Intervention 2: removing one wrong step.} Both white-balance diagnoses recover the channel gains accurately but insert a power-law tone step absent from the true pipeline. Setting its exponent to 1, changing nothing else, and running the same fixed recipe shifts the source gain from $-1.33$ and $-2.83$\dB\ to $+0.06$ and $-0.04$\dB, so the harm disappears and the edit becomes level with the unedited model. This intervention was designed after inspecting Table~\ref{tab:diag} and uses knowledge of the true pipeline that no session has: it locates the failure in a single step and does not show that the LLM can repair it.

\textbf{Ablation: no forward program.} We ran one session per pipeline in which the LLM may not write any function that simulates the source (Figure~\ref{fig:noforward}). Nine of ten still gain (0.19 to 3.78\dB) by building an inverse correction on $X$ and distilling it into the weights; one loses 1.21\dB\ although its own proxy indicated improvement. With a forward program the gain is higher on all six pipelines of groups K and H (by 0.18 to 2.12\dB) and on one of four in group~O; on the tone curve the inverse-only session lies within the spread of the forward sessions, and on white balance it is the only one that does not lose. The forward form is thus the better basis for kernels and higher-order degradations, though not a necessary one.

\textbf{What the form of the edit decides.} With the same diagnosis, the LLM's edit and the fixed recipe tie in source gain on five pipelines and differ on five, in both directions, yet the LLM's edit has the lower clean cost on all ten. Diagnostic accuracy largely decides how much is gained; the form of the edit governs how much clean-input performance is preserved.

\subsection{Transfer to a Second Network}
\label{sec:transfer}

\begin{table}[t]
\centering
\footnotesize
\setlength{\tabcolsep}{3.8pt}
\input{tab5}
\caption{Transfer of the forward diagnosis to a second network: source gain (dB) over each model's unedited weights under the fixed recipe with one session's diagnosis ($S$) or the true pipeline, their gap (shaded), and the clean cost on SwinIR-M.}
\label{tab:transfer}
\end{table}

A forward diagnosis models the imaging process, not the restoration backbone, so it does not depend on the network of the session. We took one degradation program per pipeline from an RRDB session and applied the fixed recipe with it to SwinIR-M~\cite{liang2021swinir}: nine of ten pipelines gain 0.95 to 4.92\dB\ (Table~\ref{tab:transfer}). The gap to the true pipeline mirrors RRDB, growing by at most 0.3\dB\ on nine pipelines. Clean cost is 0.38 to 0.68\dB, and all three rules fixed in advance hold. White balance is the sole failure, as its diagnosis is wrong on either backbone. Both models were pre-trained on bicubic downscaling and the edit here is the fixed recipe, so this shows that the diagnosis can be reused, not that the framework is independent of the architecture.

\section{Limitations}

\emph{Scope.} Adaptation relies on 20 unpaired images from one source, and colour steps are diagnosed unreliably, although the accurate white-balance gains show that such a step can be estimated. Two rules fixed in advance for out-of-family pipelines were not met. All experiments use $\times4$ on one bicubic-trained backbone with one closed-source LLM, no session writes weights element by element, and clean cost is measured on bicubic input only.

\emph{Strength of the evidence.} Each pipeline has only two or three sessions, which differ by up to 1.80\dB\ (Figure~\ref{fig:noforward}). The no-forward ablation and the equal-cost study use a single session per pipeline, and the latter tries only one way of lowering the cost. The test sets were also used while refining the protocol, and SRTTA is the only existing method with the same information that we compare with.

\emph{Cost and metric.} A session consumes roughly 26\,M input tokens and two hours, whereas a blind network needs no adaptation. Part of this is GPU-polling overhead: the ten ablation sessions, a different task without polling, used 5 to 15\,M. The main text evaluates PSNR-Y; under LPIPS the edited models trail BSRNet and Real-ESRNet on two of the three higher-order pipelines (appendix).

\section{Conclusion}

Blind super-resolution is conventionally tackled before deployment, by building broad robustness into a single set of weights. We invert this workflow: given 20 unpaired low-resolution images from an unknown source, an LLM diagnoses the imaging pipeline as executable code and edits the parameters of a deployed network accordingly. Because diagnosis, edit, and check form one weight-space program, individual components can be swapped, and our main comparisons are such substitutions. On ten pipelines the edits keep the average clean-input cost below 0.5\dB\ while matching or exceeding the strongest blind baseline on unknown blur kernels and higher-order degradations. Performance follows diagnostic accuracy, and colour steps are the current bottleneck: on two of four out-of-family pipelines the edited network lags behind a blind baseline. Reliable colour and tonal diagnosis and cheaper sessions are the key directions for future work.

\appendix

%% file: tab1.tex
\begin{tabular}{@{}l ccc ccc cccc c@{}}
\toprule
$\Delta$PSNR-Y (dB) & \multicolumn{3}{c}{Kernel (K)} & \multicolumn{3}{c}{Higher-order (H)} & \multicolumn{4}{c}{Outside both families (O)} & Clean \\
\cmidrule(lr){2-4}\cmidrule(lr){5-7}\cmidrule(lr){8-11}
Method & aniso. & disk & double & +JPEG & +noise & +n.+J. & Adobe & matrix & S-curve & wh.\ bal. & cost \\
\midrule
Unedited network, PSNR-Y (dB) & 25.93 & 25.23 & 21.45 & 23.13 & 23.87 & 23.58 & 23.74 & 24.56 & 21.35 & 26.53 & -- \\
\midrule
\addlinespace[2pt]\multicolumn{12}{@{}l}{\emph{No image from the source}} \\
BSRNet & $-$0.27 & 0.39 & 1.20 & \second{1.25} & 0.89 & \second{0.88} & 1.49 & 0.77 & $-$0.38 & $-$0.90 & 2.52 \\
Real-ESRNet & $-$0.43 & 0.24 & 1.15 & 1.03 & 1.04 & 0.63 & 1.45 & 0.60 & $-$0.45 & $-$1.07 & 2.60 \\
DCLS (isotropic) & $-$0.10 & 1.09 & 0.69 & 0.30 & 0.04 & 0.06 & 2.25 & 0.49 & 0.13 & $-$0.34 & 0.50 \\
DCLS (anisotropic) & 0.47 & 1.09 & 0.30 & 0.02 & 0.12 & 0.02 & \second{2.32} & 1.81 & 0.12 & $-$0.31 & 0.80 \\
CDFormer (isotropic) & 0.14 & 1.14 & 0.34 & 0.17 & 0.14 & 0.05 & \best{2.45} & 0.55 & 0.18 & \best{0.08} & 0.11 \\
CDFormer (anisotropic) & 0.61 & 1.18 & 0.55 & 0.21 & \best{1.75} & 0.07 & \second{2.32} & 1.88 & 0.16 & $-$0.07 & 0.63 \\
\addlinespace[2pt]\multicolumn{12}{@{}l}{\emph{20 unpaired LR images from the source}} \\
Self-supervised fine-tuning & $-$0.24 & 0.01 & 0.34 & $-$0.21 & $-$0.80 & $-$0.22 & 0.02 & $-$0.05 & $-$0.01 & $-$0.40 & 0.80--0.93 \\
SRTTA (best of four variants) & 0.14 & 0.24 & 0.32 & 0.81 & 0.12 & 0.30 & 0.67 & 0.30 & $-$0.05 & \second{0.01} & 0.08--2.75 \\
Input colour map from $S$ & 0.00 & 0.00 & 0.00 & 0.01 & 0.06 & $-$0.01 & 0.23 & 0.01 & 2.77 & $-$3.16 & 0.00--5.67 \\
DCLS kernel + fixed recipe & 0.33 & 0.70 & 0.37 & $-$0.04 & 0.16 & $-$0.03 & 2.29 & 1.57 & 0.01 & $-$0.07 & 0.36--0.70 \\
Our $S$ + fixed recipe & \second{0.98} & \second{1.32} & \second{3.93} & 1.08 & 1.55 & 0.78 & 1.87 & \second{2.01} & \best{4.54} & $-$2.08 & 0.63--1.07 \\
\rowcolor{oursrow}\textbf{Ours} (LLM-written $S$, $E$, $C$) & \best{1.05} & \best{1.49} & \best{4.02} & \best{1.26} & \second{1.66} & \best{0.92} & 2.07 & \best{2.10} & \second{4.03} & $-$0.99 & 0.13--0.49 \\
\addlinespace[2pt]\multicolumn{12}{@{}l}{\emph{Pipeline known (reference)}} \\
\textcolor{refgrey}{True pipeline + fixed recipe} & \textcolor{refgrey}{1.04} & \textcolor{refgrey}{1.68} & \textcolor{refgrey}{5.01} & \textcolor{refgrey}{1.18} & \textcolor{refgrey}{1.63} & \textcolor{refgrey}{0.83} & \textcolor{refgrey}{3.04} & \textcolor{refgrey}{2.33} & \textcolor{refgrey}{4.82} & \textcolor{refgrey}{0.37} & \textcolor{refgrey}{0.60--0.88} \\
\bottomrule
\end{tabular}

%% file: tab5.tex
\begin{tabular}{@{}l cc>{\columncolor{gapcol}}c cc>{\columncolor{gapcol}}c c@{}}
\toprule
 & \multicolumn{3}{c}{RRDB (written for)} & \multicolumn{4}{c}{SwinIR-M (transferred to)} \\
\cmidrule{2-4}\cmidrule{5-8}
Pipeline & $S$ & true & \multicolumn{1}{c}{gap} & $S$ & true & \multicolumn{1}{c}{gap} & cost \\
\midrule
Anisotropic & 0.91 & 1.04 & 0.13 & 1.07 & 1.29 & 0.22 & 0.43 \\
Disk & 1.61 & 1.68 & 0.07 & 1.85 & 1.90 & 0.05 & 0.41 \\
Double image & 4.32 & 5.01 & 0.68 & 4.65 & 5.39 & 0.74 & 0.57 \\
\addlinespace[2pt]
Blur+JPEG & 1.03 & 1.18 & 0.16 & 1.26 & 1.38 & 0.12 & 0.40 \\
Blur+noise & 1.49 & 1.63 & 0.15 & 1.61 & 1.78 & 0.17 & 0.38 \\
Blur+n.+JPEG & 0.78 & 0.83 & 0.05 & 0.95 & 1.05 & 0.10 & 0.39 \\
\addlinespace[2pt]
Adobe & 2.04 & 3.04 & 1.00 & 2.44 & 3.44 & 1.00 & 0.66 \\
Wrong matrix & 1.72 & 2.33 & 0.62 & 1.82 & 2.63 & 0.81 & 0.42 \\
S-curve & 4.62 & 4.82 & 0.20 & 4.92 & 5.31 & 0.39 & 0.39 \\
White balance & \textcolor{bestred}{$-$1.33} & 0.37 & 1.70 & \textcolor{bestred}{$-$1.51} & 0.66 & 2.17 & 0.68 \\
\bottomrule
\end{tabular}

%% file: useofai.tex
\section*{Use of AI}
The authors conceived the problem, designed the framework and the experiments, analysed the results and wrote the paper, and take full responsibility for its content. The LLM that writes the diagnoses and the weight edits is the object of study. AI tools assisted in running experiments, drawing figures and polishing the text.

%% file: appendix_body.tex
\section{Pipelines}

Table~\ref{tab:pipes} lists the ten pipelines with their parameters. The parameters were drawn once from a fixed random seed and were not tuned. Every pipeline ends with sampling by a factor of 4 and rounding to 8 bits. Kernel widths are standard deviations in high-resolution pixels.

\begin{table*}[t]
\centering\small
\begin{tabular}{@{}l p{0.40\textwidth} p{0.40\textwidth}@{}}
\toprule
Pipeline & Steps & Parameters \\
\midrule
Anisotropic & anisotropic Gaussian kernel & widths 2.101 / 1.387, angle 24.57$^\circ$ \\
Disk & defocus disk kernel & radius 3.427 \\
Double image & sum of two Gaussian lobes & width 1.081, distance 5.792, angle 35.13$^\circ$, weight of the main lobe 0.697 \\
\addlinespace[2pt]
Blur+JPEG & Gaussian blur, JPEG 4:2:0 & width 1.228, quality 41 \\
Blur+noise & Gaussian blur, white Gaussian noise & width 2.157, noise 6.891 (of 255) \\
Blur+n.+JPEG & anisotropic blur, noise, JPEG 4:2:0 & widths 1.928 / 1.454, angle 106.70$^\circ$, noise 6.863, quality 61 \\
\addlinespace[2pt]
Adobe & Gaussian blur; Adobe RGB (1998) codes shown as sRGB & width 2.462 \\
Wrong matrix & anisotropic blur; YCbCr encoded with BT.601, decoded with BT.709 & widths 2.670 / 1.690, angle 76.92$^\circ$ \\
White balance & defocus disk; white-balance error in linear light & radius 2.759, gains 0.816 (red), 1.270 (blue) \\
S-curve & Gaussian blur; contrast curve $x^a/(x^a+(1-x)^a)$ on the code values & width 2.433, $a=1.653$ \\
\bottomrule
\end{tabular}
\caption{The ten pipelines. On 8-bit code values the white-balance gains correspond to 0.919 and 1.105.}
\label{tab:pipes}
\end{table*}

\section{Results per Session}

Table~\ref{tab:sessions} gives every one of the 26 scored sessions: the source gain and clean cost of the LLM's own edit, the same two numbers for the fixed recipe applied with that session's degradation program, and the fidelity of the degradation program to the true pipeline (as in \MainDiagTab). Four further sessions were cut off by the token quota before they delivered weights and are not scored. Fidelity on the pipeline with blur and noise is at its ceiling: the true pipeline with another noise seed scores 28.4\dB\ there, and 31.0\dB\ on the pipeline with blur, noise and JPEG.

\begin{table}[!t]
\centering\footnotesize
\setlength{\tabcolsep}{3pt}
\resizebox{\ifdim\width>\columnwidth\columnwidth\else\width\fi}{!}{\input{app/appA_sessions}}
\caption{All 26 scored sessions. Gains in PSNR-Y (dB) over the unedited network on 200 source images; clean cost (dB) on 328 clean images; fidelity (dB) of the session's degradation program to the true pipeline on 100 images.}
\label{tab:sessions}
\end{table}

\section{Other Metrics}

The main table gives gains in PSNR-Y; Table~\ref{tab:psnr} gives the absolute values. Tables~\ref{tab:ssim} to~\ref{tab:share} repeat the main comparison for SSIM, LPIPS, PSNR-Y after a colour alignment of the output, and the share of clean images that lose more than 3\dB. Table~\ref{tab:ci} gives bootstrap intervals for the main comparison. The alignment fits, per image, a polynomial map from the output colours to the reference and removes what a global colour or tone map could explain. On the tone curve it reduces the gain of the edited network from 4.03 to 1.55\dB\ and changes that of the best blind network from 0.18 to 0.63\dB.

\begin{table*}[t]
\centering\footnotesize
\input{app/appB_psnr}
\caption{PSNR-Y (dB) on the source images, 200 per pipeline. Rows with a diagnosis are means over the sessions of a pipeline.}
\label{tab:psnr}
\end{table*}

\begin{table*}[t]
\centering\footnotesize
\input{app/appB_ssim}
\caption{SSIM on the luminance channel, source images (higher is better).}
\label{tab:ssim}
\end{table*}

\begin{table*}[t]
\centering\footnotesize
\input{app/appB_lpips}
\caption{LPIPS, source images (lower is better). On two of the three higher-order pipelines BSRNet and Real-ESRNet have a lower LPIPS than the edited network.}
\label{tab:lpips}
\end{table*}

\begin{table*}[t]
\centering\footnotesize
\input{app/appB_al}
\caption{Gain in PSNR-Y (dB) after colour alignment of the outputs.}
\label{tab:aligned}
\end{table*}

\begin{table*}[t]
\centering\footnotesize
\input{app/appB_share}
\caption{Share of the 328 clean images that lose more than 3\dB\ against the unedited network.}
\label{tab:share}
\end{table*}

\begin{table*}[t]
\centering\footnotesize
\input{app/appB_ci}
\caption{Paired bootstrap over the test images (10{,}000 resamples, 95\% percentile intervals): source gain of the edited network over the unedited one, its difference to the best blind network of each pipeline, both on the 200 source images, and the clean cost on the 328 clean images. Per image, the edited network's PSNR-Y is the mean over the sessions of the pipeline. The intervals cover the choice of test images only, not the variation between sessions, and the best blind network is chosen on the same images, which favours it. The method was fixed before the intervals were computed.}
\label{tab:ci}
\end{table*}

\section{Equal-Cost Comparison}

Table~\ref{tab:eq} holds the numbers behind \MainCostFig. For one session per pipeline, the edit of the fixed recipe (same degradation program) is scaled towards the original weights in steps of 0.1 until its clean cost on validation images does not exceed that of the session. On seven pipelines the scaled edit ends below the session's clean cost on the test images, by 0.03 to 0.38\dB, so the match is not exact; the disk pipeline, with 0.62\dB\ on both sides, is the cleanest cell. Scaling is the only way of lowering the cost that we tried; we did not rerun the fixed recipe with a stronger clean-image constraint.

\begin{table}[!t]
\centering\footnotesize
\setlength{\tabcolsep}{4pt}
\resizebox{\ifdim\width>\columnwidth\columnwidth\else\width\fi}{!}{\input{app/appC_eq}}
\caption{Source gain in dB (clean cost in brackets) at equal clean cost; one session per pipeline.}
\label{tab:eq}
\end{table}

\section{Methods Using the Same 20 Images}

\textbf{SRTTA.} Table~\ref{tab:srtta} gives the four variants we ran: the released EDSR model and a port to RRDB, each adapted once on the 20 images or online on the test stream. Gains are relative to each variant's own unadapted network. The main table reports the best variant per pipeline, which favours SRTTA. The port deviates from the release in five places that are listed with the code; hyper-parameters are the published $\times4$ settings and were not tuned for RRDB. The degradation classifier, trained for blur, noise and JPEG, labels 14, 11 and 19 of the 20 images as not degraded on the three kernel pipelines.

\begin{table}[!t]
\centering\footnotesize
\setlength{\tabcolsep}{3pt}
\resizebox{\ifdim\width>\columnwidth\columnwidth\else\width\fi}{!}{\input{app/appD_srtta}}
\caption{SRTTA: source gain in dB over its own base network (clean cost in brackets).}
\label{tab:srtta}
\end{table}

\textbf{Fine-tuning a blind network.} Table~\ref{tab:bsrft} starts from BSRNet, which has the architecture of $\theta_0$, and fine-tunes all its weights with the self-supervised recipe on the 20 images (each image as target, its bicubic reduction as input), once on these 20 pairs alone and once mixed with 16 clean bicubic pairs. Each variant is one training run; nothing is selected and no clean-cost limit is applied. Fine-tuning moves BSRNet towards bicubic input: the source gain falls below that of the untouched BSRNet on nine and eight of the ten pipelines, and the clean cost stays between 1.77 and 2.92\dB. Our edit is above the first variant on all ten pipelines and above the second on nine (white balance is the exception), at a lower clean cost on all ten.

\begin{table*}[t]
\centering\footnotesize
\input{app/appD_bsrft}
\caption{BSRNet fine-tuned on the same 20 images: source gain in dB over $\theta_0$ (clean cost in brackets). Bold: highest gain per pipeline.}
\label{tab:bsrft}
\end{table*}

\textbf{Kernel as the basis.} Table~\ref{tab:kernel} compares the fixed recipe fed by a kernel estimated with DCLS (mean of the estimates on the 20 images, two estimator settings) with the same recipe fed by the session's degradation program. A kernel alone cannot express noise, JPEG or a tone step, and averaging the estimates over 20 images is our construction and not a published method. We did not examine why the kernel basis reaches 1.57 and 2.29\dB\ on two colour pipelines.

\begin{table}[!t]
\centering\footnotesize
\resizebox{\ifdim\width>\columnwidth\columnwidth\else\width\fi}{!}{\input{app/appD_kernel}}
\caption{Fixed recipe with a DCLS-estimated kernel against the same recipe with the LLM's degradation program: source gain (dB), mean over sessions for the latter.}
\label{tab:kernel}
\end{table}

\section{All 26 Diagnoses}

Table~\ref{tab:alldiag} summarises what each of the 26 degradation programs contains, read from the code by hand. Sessions are numbered as in Table~\ref{tab:sessions}.

\begin{table*}[t]
\centering\footnotesize
\begin{tabular}{@{}l p{0.26\textwidth} p{0.56\textwidth}@{}}
\toprule
Pipeline & True pipeline & Diagnoses \\
\midrule
Anisotropic & Gaussian 2.10 / 1.39 at 24.6$^\circ$ & (1) 1.56 / 0.60 at 20$^\circ$, convolved with a $4\times4$ box; (2) covariance form with principal widths 2.05 / 1.40 at 26.5$^\circ$ \\
Disk & radius 3.43 & (1) aperture of radius 3.41; (2) Gaussian of width 2.0, wrong form; (3) disk of radius 3.4 \\
Double image & two lobes of width 1.08, offset (4.74, 3.33), weights 0.70 / 0.30 & (1) offset (4.57, 3.72), width 0.97, weights 0.71 / 0.29; (2) offset (4.59, 3.31), widths 0.72 and 0.53, weights 0.72 / 0.28; (3) offset (4.77, 3.66), two elliptical lobes, weights 0.74 / 0.26. All three find the double image; the remaining gap is in the lobe widths \\
\addlinespace[2pt]
Blur+JPEG & width 1.23, quality 41 & quality 41 in all three; blur as a $4\times4$ area mean (1) or an antialiased cubic (2, 3) \\
Blur+noise & width 2.16, noise 6.89 & noise 7.0 in all three; blur of width 1.7 plus cubic, 2.0, 1.8 plus cubic \\
Blur+n.+JPEG & 1.93 / 1.45 at 106.7$^\circ$, noise 6.86, quality 61 & quality 61 in both; noise 7.0 (1) and 6.65 (2); both a blur that is longer vertically. Three steps, in the right order \\
\addlinespace[2pt]
Adobe & width 2.46, then Adobe RGB codes read as sRGB & neither has a gamut or transfer step. (1) width 2.05 plus cubic, chroma scaled by 0.78, and a local brightness mix that does not exist; (2) cubic plus a small blur, chroma scaled by 0.75, and a random black and white level that does not exist \\
Wrong matrix & 2.67 / 1.69 at 76.9$^\circ$, then the matrix mismatch & kernel only, in all three: 2.38 / 1.2 at 78$^\circ$; 2.4 / 1.10 at 77.5$^\circ$; 2.15 / 0.95 at 83$^\circ$. No colour step in any \\
S-curve & width 2.43, curve with $a=1.65$ & (1) the same functional form with $a=1.55$; (2) width 2.38, mean of a smoothstep and a cosine curve; (3) width 2.05 plus cubic, smoothstep \\
White balance & disk of radius 2.76, gains 0.919 / 1.105 on code values & (1) gains 0.914 / 1.085, a power of 1.13, plain bicubic; (2) gains 0.914 / 1.10, a power of 1.26, plain bicubic. Gains close to the truth, disk blur missed, one tone step that does not exist \\
\bottomrule
\end{tabular}
\caption{The 26 diagnoses against the true pipelines.}
\label{tab:alldiag}
\end{table*}

\textbf{White balance, step by step.} For the two white-balance programs we changed one step at a time and measured the fidelity again (post hoc). As written: 27.5 and 22.8\dB. Power step removed: 39.3 and 40.9\dB. Colour gains removed instead: 25.3 and 21.8\dB. True disk blur with the session's gains and no power step: 42.3 and 46.5\dB. The failure is therefore the tone step and the missed blur, not the colour gains. With the power step removed and nothing else changed, the fixed recipe gives $+0.06$ and $-0.04$\dB\ in place of $-1.33$ and $-2.83$\dB, at a clean cost of 0.48 and 0.63 in place of 0.86 and 1.28\dB.

\section{Visual Comparison on All Pipelines}

\begin{figure*}[t]
\centering
\includegraphics[width=\textwidth]{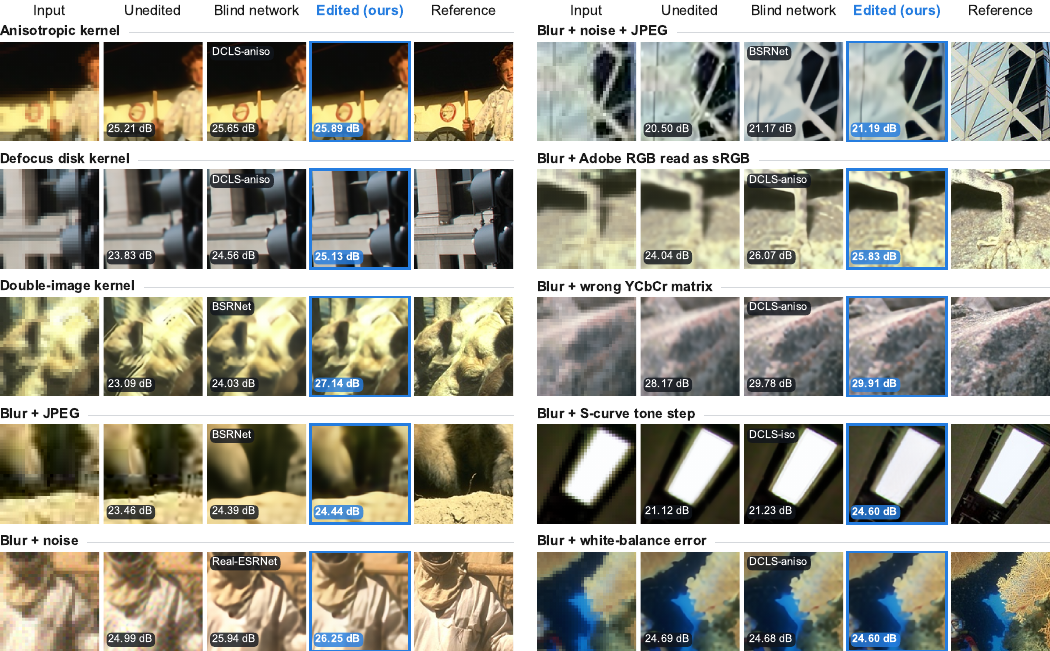}
\caption{Median-gain image of each pipeline: source input, unedited network, best blind network for that pipeline among BSRNet, Real-ESRNet and DCLS (named on the crop; CDFormer was added later and is not shown), edited network, reference. PSNR-Y of the whole image on each crop.}
\label{fig:allvisual}
\end{figure*}

Figure~\ref{fig:allvisual} shows, for every pipeline, the image with the median per-image gain of the edited network, under the selection and crop rules given in the paper. On several pipelines the rule places the crop on texture where the outputs are hard to tell apart; no crop was replaced.

\section{Rules Fixed in Advance and Their Outcomes}

Every rule below was written down before the corresponding numbers were read. Differences within 0.15\dB\ count as level.

\textbf{Main table.} The rules were fixed when four blind networks were compared; the outcomes are the same against six. Above the best blind network on at least three of four pipelines in group~O: \emph{does not hold} (two). Above on at least three of four in group~O after colour alignment, and above the colour map of its own diagnosis: \emph{does not hold} (two; four). Clean cost at most 1.0\dB\ on at least nine of ten: \emph{holds} (ten).

\textbf{Kernel as the basis.} Degradation program above the kernel basis on at least six of ten and below on at most one: \emph{does not hold} (eight above, two below). Above on at least two of three in group~K and in group~H: \emph{holds} (three and three). Kernel basis gains more than 0.15\dB\ on at least eight of ten: \emph{does not hold} (six).

\textbf{SRTTA.} Edited network above the best SRTTA variant on at least seven of ten: \emph{holds} (nine). Both 20-image variants within the clean-cost limit on all ten: \emph{does not hold} (seven).

\textbf{Equal cost.} Edited network above the scaled fixed recipe on at least six of ten and below on at most two: \emph{holds} (nine, one). Clean costs within 0.2\dB\ of each other on at least eight: \emph{holds} (eight). Unscaled rerun within 0.3\dB\ of the stored result on at least eight: \emph{holds} (ten).

\textbf{Second network.} Gain above 0.15\dB\ on at least eight of ten: \emph{holds} (nine). Gap to the true pipeline not more than 0.3\dB\ larger than on the first network on at least seven: \emph{holds} (nine). Clean cost within the limit on at least nine: \emph{holds} (ten).

\textbf{No forward program.} The ablation was read in three rounds of three, three and four pipelines. Rule per round, that the lowest session with a forward program is above the session without by more than 0.15\dB\ on all three, on at least two of three, and on at least three of four: \emph{does not hold} (two of three), \emph{holds} (three of three), \emph{does not hold} (two of four).

\textbf{Diagnosis fidelity.} Above plain bicubic in at least 23 of 26 programs: \emph{not met} (21; three of the five are the blur-and-noise pipeline, where the measure is at its noise ceiling). All five programs for the anisotropic and disk kernels at 45\dB\ or more: \emph{not met} (four). Positive rank correlation between fidelity and gain: \emph{met} (0.51).

\textbf{White-balance intervention (post hoc).} Both edited diagnoses improve by more than 0.15\dB: \emph{met}. Both gains above $+0.15$\dB: \emph{not met}. Both above $-0.15$\dB: \emph{met}.

\section{Ablation without a Forward Program}

Table~\ref{tab:noforward} gives the numbers behind the figure of this ablation in the main text, with the clean cost of the session without a forward program.

\begin{table}[!ht]
\centering
\footnotesize
\setlength{\tabcolsep}{2.2pt}
\input{tab4}
\caption{Ablation without a forward program: source gain in dB (clean cost in brackets) of one session per pipeline that may not simulate the source, the gains of the sessions with a forward program, the lowest of these minus the session without, and self-supervised fine-tuning on the same 20 images. Bold: highest gain per pipeline.}
\label{tab:noforward}
\end{table}

\section{Pipelines with a Local Luminance Step}

Three of the four pipelines of group~O are colour steps that hardly enter PSNR-Y, and the fourth is a global tone map. After the main table was complete we therefore ran three more pipelines whose last step changes the luminance locally: a Gaussian blur (width 2.116, 2.122 and 1.851) followed, on the low-resolution image, by RGGB Bayer sampling with bilinear demosaicing, by lateral chromatic aberration (red magnified and blue reduced by 1.15\% about the centre), or by vignetting in linear light (gain $1-0.452\,r^2$, $r$ the distance from the centre over the half diagonal). Parameters were drawn once from a fixed seed. The protocol, the test images and the margin are those of the main table, with two sessions per pipeline.

Table~\ref{tab:lum} gives the results. On demosaicing and lateral chromatic aberration both sessions are above the best blind network by more than 1.6\dB\ and within 0.2\dB\ of the fixed recipe on the true pipeline, at a clean cost below 0.5\dB. Vignetting is the weak case: one session gains 0.23\dB\ at a clean cost of 1.19\dB, above our limit of 1.0\dB, and the other 1.05\dB\ at 0.60\dB. Their mean of 0.64\dB\ is level with CDFormer (0.52\dB) by our margin and below the fixed recipe on the true pipeline (1.48\dB); after a global colour alignment of the outputs the better session is at 0.43\dB\ against 0.59\dB\ for CDFormer. Two sessions per pipeline do not measure the variance between sessions.

\begin{table*}[t]
\centering\footnotesize
\input{app/appE_lum}
\caption{Three pipelines with a local luminance step: source gain in dB over $\theta_0$ (clean cost in brackets). Bold: highest gain among the best blind network, self-supervised fine-tuning and our mean; the fixed recipe on the true pipeline is a reference.}
\label{tab:lum}
\end{table*}

%% file: app/appA_sessions.tex
\begin{tabular}{@{}lc cc cc c@{}}
\toprule
 & & \multicolumn{2}{c}{LLM's edit} & \multicolumn{2}{c}{Its $S$ + fixed recipe} & \\
\cmidrule(lr){3-4}\cmidrule(lr){5-6}
Pipeline & Session & gain & clean cost & gain & clean cost & Fidelity of $S$ \\
\midrule
Anisotropic & 1 & 0.99 & 0.20 & 0.91 & 0.63 & 49.0 \\
 & 2 & 1.12 & 0.31 & 1.05 & 0.66 & 57.8 \\
\addlinespace[2pt]
Disk & 1 & 1.74 & 0.62 & 1.61 & 0.67 & 55.0 \\
 & 2 & 0.95 & 0.29 & 0.71 & 0.62 & 44.9 \\
 & 3 & 1.79 & 0.57 & 1.65 & 0.68 & 56.6 \\
\addlinespace[2pt]
Double image & 1 & 4.42 & 0.46 & 4.32 & 0.89 & 38.8 \\
 & 2 & 3.20 & 0.48 & 3.13 & 0.94 & 32.2 \\
 & 3 & 4.44 & 0.33 & 4.32 & 0.91 & 38.4 \\
\addlinespace[2pt]
Blur+JPEG & 1 & 1.32 & 0.38 & 1.20 & 0.74 & 35.8 \\
 & 2 & 1.24 & 0.21 & 1.03 & 0.73 & 33.8 \\
 & 3 & 1.23 & 0.27 & 1.01 & 0.73 & 33.8 \\
\addlinespace[2pt]
Blur+noise & 1 & 1.66 & 0.20 & 1.53 & 0.63 & 28.3 \\
 & 2 & 1.66 & 0.05 & 1.63 & 0.61 & 28.3 \\
 & 3 & 1.66 & 0.12 & 1.49 & 0.64 & 28.3 \\
\addlinespace[2pt]
Blur+n.+JPEG & 1 & 0.93 & 0.23 & 0.77 & 0.72 & 30.8 \\
 & 2 & 0.91 & 0.29 & 0.78 & 0.72 & 30.7 \\
\addlinespace[2pt]
Adobe & 1 & 2.03 & 0.31 & 1.70 & 0.85 & 34.1 \\
 & 2 & 2.11 & 0.43 & 2.04 & 0.93 & 32.0 \\
\addlinespace[2pt]
Wrong matrix & 1 & 2.26 & 0.46 & 2.16 & 0.67 & 42.9 \\
 & 2 & 2.29 & 0.31 & 2.17 & 0.69 & 42.7 \\
 & 3 & 1.75 & 0.31 & 1.72 & 0.67 & 41.2 \\
\addlinespace[2pt]
S-curve & 1 & 3.65 & 0.55 & 4.62 & 0.89 & 39.5 \\
 & 2 & 5.12 & 0.55 & 4.88 & 0.52 & 40.9 \\
 & 3 & 3.32 & 0.28 & 4.11 & 0.87 & 38.2 \\
\addlinespace[2pt]
White balance & 1 & $-$0.13 & 0.29 & $-$1.33 & 0.86 & 27.5 \\
 & 2 & $-$1.86 & 0.45 & $-$2.83 & 1.28 & 22.8 \\
\bottomrule
\end{tabular}

%% file: app/appB_psnr.tex
\begin{tabular}{@{}l cccccccccc@{}}
\toprule
Method & aniso. & disk & double & +JPEG & +noise & +n.+J. & Adobe & matrix & S-curve & wh.\ bal. \\
\midrule
Unedited & 25.93 & 25.23 & 21.45 & 23.13 & 23.87 & 23.58 & 23.74 & 24.56 & 21.35 & 26.53 \\
BSRNet & 25.66 & 25.62 & 22.64 & 24.37 & 24.76 & 24.47 & 25.23 & 25.33 & 20.97 & 25.64 \\
Real-ESRNet & 25.50 & 25.47 & 22.59 & 24.15 & 24.91 & 24.22 & 25.19 & 25.16 & 20.90 & 25.47 \\
DCLS (iso.) & 25.83 & 26.32 & 22.14 & 23.43 & 23.91 & 23.64 & 25.99 & 25.05 & 21.48 & 26.19 \\
DCLS (aniso.) & 26.39 & 26.32 & 21.75 & 23.15 & 23.99 & 23.60 & 26.06 & 26.37 & 21.47 & 26.22 \\
CDFormer (iso.) & 26.07 & 26.38 & 21.79 & 23.29 & 24.02 & 23.63 & 26.19 & 25.11 & 21.53 & 26.61 \\
CDFormer (aniso.) & 26.54 & 26.41 & 22.00 & 23.33 & 25.63 & 23.65 & 26.06 & 26.44 & 21.51 & 26.46 \\
Self-sup.\ fine-tuning & 25.68 & 25.24 & 21.79 & 22.91 & 23.07 & 23.36 & 23.76 & 24.51 & 21.34 & 26.14 \\
Colour map from $S$ & 25.93 & 25.24 & 21.45 & 23.13 & 23.93 & 23.57 & 23.97 & 24.57 & 24.12 & 23.38 \\
Our $S$ + fixed recipe & 26.91 & 26.55 & 25.37 & 24.20 & 25.42 & 24.36 & 25.61 & 26.57 & 25.89 & 24.46 \\
\textbf{Ours} & 26.98 & 26.72 & 25.47 & 24.39 & 25.53 & 24.50 & 25.81 & 26.66 & 25.38 & 25.54 \\
True pipeline + recipe & 26.97 & 26.91 & 26.45 & 24.31 & 25.50 & 24.41 & 26.78 & 26.89 & 26.17 & 26.91 \\
\bottomrule
\end{tabular}

%% file: app/appB_ssim.tex
\begin{tabular}{@{}l cccccccccc@{}}
\toprule
Method & aniso. & disk & double & +JPEG & +noise & +n.+J. & Adobe & matrix & S-curve & wh.\ bal. \\
\midrule
Unedited & 0.735 & 0.699 & 0.550 & 0.582 & 0.581 & 0.591 & 0.633 & 0.674 & 0.651 & 0.759 \\
BSRNet & 0.707 & 0.706 & 0.587 & 0.642 & 0.667 & 0.646 & 0.691 & 0.695 & 0.658 & 0.712 \\
Real-ESRNet & 0.717 & 0.715 & 0.594 & 0.644 & 0.676 & 0.647 & 0.706 & 0.705 & 0.665 & 0.720 \\
DCLS (iso.) & 0.728 & 0.743 & 0.572 & 0.590 & 0.595 & 0.594 & 0.738 & 0.699 & 0.673 & 0.746 \\
DCLS (aniso.) & 0.749 & 0.743 & 0.564 & 0.580 & 0.589 & 0.591 & 0.740 & 0.747 & 0.675 & 0.748 \\
CDFormer (iso.) & 0.740 & 0.747 & 0.564 & 0.590 & 0.594 & 0.593 & 0.747 & 0.703 & 0.675 & 0.761 \\
CDFormer (aniso.) & 0.753 & 0.746 & 0.574 & 0.591 & 0.699 & 0.594 & 0.740 & 0.750 & 0.679 & 0.755 \\
Self-sup.\ fine-tuning & 0.725 & 0.700 & 0.557 & 0.565 & 0.487 & 0.573 & 0.635 & 0.672 & 0.651 & 0.745 \\
Colour map from $S$ & 0.735 & 0.699 & 0.550 & 0.582 & 0.592 & 0.590 & 0.644 & 0.675 & 0.648 & 0.750 \\
Our $S$ + fixed recipe & 0.765 & 0.752 & 0.724 & 0.640 & 0.694 & 0.644 & 0.740 & 0.756 & 0.740 & 0.744 \\
\textbf{Ours} & 0.766 & 0.757 & 0.726 & 0.644 & 0.696 & 0.647 & 0.735 & 0.758 & 0.730 & 0.751 \\
True pipeline + recipe & 0.768 & 0.762 & 0.758 & 0.643 & 0.698 & 0.647 & 0.758 & 0.764 & 0.745 & 0.766 \\
\bottomrule
\end{tabular}

%% file: app/appB_lpips.tex
\begin{tabular}{@{}l cccccccccc@{}}
\toprule
Method & aniso. & disk & double & +JPEG & +noise & +n.+J. & Adobe & matrix & S-curve & wh.\ bal. \\
\midrule
Unedited & 0.338 & 0.421 & 0.350 & 0.568 & 0.709 & 0.590 & 0.529 & 0.443 & 0.488 & 0.312 \\
BSRNet & 0.381 & 0.381 & 0.418 & 0.473 & 0.430 & 0.465 & 0.399 & 0.393 & 0.428 & 0.387 \\
Real-ESRNet & 0.374 & 0.372 & 0.404 & 0.475 & 0.423 & 0.465 & 0.386 & 0.381 & 0.421 & 0.382 \\
DCLS (iso.) & 0.345 & 0.328 & 0.362 & 0.578 & 0.719 & 0.604 & 0.317 & 0.390 & 0.434 & 0.337 \\
DCLS (aniso.) & 0.301 & 0.326 & 0.368 & 0.584 & 0.722 & 0.599 & 0.316 & 0.308 & 0.429 & 0.331 \\
CDFormer (iso.) & 0.331 & 0.328 & 0.344 & 0.563 & 0.711 & 0.590 & 0.309 & 0.387 & 0.434 & 0.315 \\
CDFormer (aniso.) & 0.300 & 0.325 & 0.354 & 0.570 & 0.383 & 0.594 & 0.323 & 0.308 & 0.423 & 0.319 \\
Self-sup.\ fine-tuning & 0.324 & 0.391 & 0.334 & 0.522 & 0.609 & 0.547 & 0.514 & 0.427 & 0.473 & 0.293 \\
Colour map from $S$ & 0.338 & 0.421 & 0.350 & 0.565 & 0.629 & 0.583 & 0.516 & 0.442 & 0.506 & 0.303 \\
Our $S$ + fixed recipe & 0.291 & 0.303 & 0.313 & 0.471 & 0.382 & 0.464 & 0.326 & 0.307 & 0.330 & 0.323 \\
\textbf{Ours} & 0.301 & 0.308 & 0.322 & 0.498 & 0.397 & 0.485 & 0.342 & 0.315 & 0.358 & 0.321 \\
True pipeline + recipe & 0.283 & 0.287 & 0.289 & 0.469 & 0.378 & 0.461 & 0.306 & 0.294 & 0.326 & 0.295 \\
\bottomrule
\end{tabular}

%% file: app/appB_al.tex
\begin{tabular}{@{}l cccccccccc@{}}
\toprule
Method & aniso. & disk & double & +JPEG & +noise & +n.+J. & Adobe & matrix & S-curve & wh.\ bal. \\
\midrule
BSRNet & $-$0.37 & 0.23 & 0.95 & 1.18 & 0.80 & 0.86 & 1.25 & 0.58 & 0.45 & $-$0.99 \\
Real-ESRNet & $-$0.47 & 0.18 & 0.98 & 1.06 & 0.87 & 0.73 & 1.21 & 0.49 & 0.53 & $-$1.10 \\
DCLS (iso.) & $-$0.09 & 0.96 & 0.52 & 0.26 & 0.00 & 0.07 & 2.28 & 0.46 & 0.47 & $-$0.29 \\
DCLS (aniso.) & 0.39 & 0.96 & 0.29 & 0.03 & 0.08 & 0.03 & 2.31 & 1.72 & 0.55 & $-$0.31 \\
CDFormer (iso.) & 0.14 & 1.03 & 0.28 & 0.16 & 0.11 & 0.05 & 2.52 & 0.51 & 0.52 & 0.10 \\
CDFormer (aniso.) & 0.53 & 1.05 & 0.44 & 0.20 & 1.54 & 0.08 & 2.34 & 1.80 & 0.63 & $-$0.08 \\
Self-sup.\ fine-tuning & $-$0.25 & 0.00 & 0.23 & $-$0.21 & $-$0.85 & $-$0.22 & 0.02 & $-$0.05 & $-$0.02 & $-$0.41 \\
Colour map from $S$ & 0.00 & 0.00 & 0.00 & 0.01 & 0.05 & $-$0.01 & 0.01 & 0.00 & $-$0.07 & $-$0.02 \\
Our $S$ + fixed recipe & 0.86 & 1.17 & 3.64 & 1.02 & 1.30 & 0.75 & 1.89 & 1.89 & 1.77 & $-$0.43 \\
\textbf{Ours} & 0.94 & 1.33 & 3.74 & 1.18 & 1.40 & 0.88 & 1.90 & 1.98 & 1.55 & $-$0.24 \\
True pipeline + recipe & 0.91 & 1.51 & 4.72 & 1.12 & 1.38 & 0.80 & 2.51 & 2.04 & 1.87 & 0.18 \\
\bottomrule
\end{tabular}

%% file: app/appB_share.tex
\begin{tabular}{@{}l cccccccccc@{}}
\toprule
Method & aniso. & disk & double & +JPEG & +noise & +n.+J. & Adobe & matrix & S-curve & wh.\ bal. \\
\midrule
Unedited & 0.00 & 0.00 & 0.00 & 0.00 & 0.00 & 0.00 & 0.00 & 0.00 & 0.00 & 0.00 \\
BSRNet & 0.36 & 0.36 & 0.36 & 0.36 & 0.36 & 0.36 & 0.36 & 0.36 & 0.36 & 0.36 \\
Real-ESRNet & 0.38 & 0.38 & 0.38 & 0.38 & 0.38 & 0.38 & 0.38 & 0.38 & 0.38 & 0.38 \\
DCLS (iso.) & 0.01 & 0.01 & 0.01 & 0.01 & 0.01 & 0.01 & 0.01 & 0.01 & 0.01 & 0.01 \\
DCLS (aniso.) & 0.03 & 0.03 & 0.03 & 0.03 & 0.03 & 0.03 & 0.03 & 0.03 & 0.03 & 0.03 \\
CDFormer (iso.) & 0.00 & 0.00 & 0.00 & 0.00 & 0.00 & 0.00 & 0.00 & 0.00 & 0.00 & 0.00 \\
CDFormer (aniso.) & 0.01 & 0.01 & 0.01 & 0.01 & 0.01 & 0.01 & 0.01 & 0.01 & 0.01 & 0.01 \\
Self-sup.\ fine-tuning & 0.01 & 0.01 & 0.01 & 0.01 & 0.01 & 0.01 & 0.01 & 0.01 & 0.01 & 0.01 \\
Colour map from $S$ & 0.00 & 0.00 & 0.00 & 0.00 & 0.00 & 0.00 & 0.23 & 0.00 & 0.80 & 0.72 \\
Our $S$ + fixed recipe & 0.00 & 0.01 & 0.02 & 0.01 & 0.01 & 0.01 & 0.02 & 0.01 & 0.02 & 0.06 \\
\textbf{Ours} & 0.00 & 0.00 & 0.00 & 0.01 & 0.00 & 0.01 & 0.00 & 0.00 & 0.00 & 0.01 \\
True pipeline + recipe & 0.00 & 0.01 & 0.01 & 0.01 & 0.01 & 0.01 & 0.03 & 0.02 & 0.02 & 0.01 \\
\bottomrule
\end{tabular}

%% file: app/appB_ci.tex
\begin{tabular}{@{}l c l c c@{}}
\toprule
Pipeline & Gain over $\theta_0$ & Best blind network & Ours $-$ best blind & Clean cost \\
\midrule
Anisotropic & 1.05 [0.91, 1.20] & CDFormer (aniso.) & 0.44 [0.38, 0.51] & 0.25 [0.22, 0.29] \\
Disk & 1.49 [1.35, 1.64] & CDFormer (aniso.) & 0.31 [0.26, 0.38] & 0.49 [0.44, 0.55] \\
Double image & 4.02 [3.76, 4.29] & BSRNet & 2.83 [2.64, 3.02] & 0.42 [0.38, 0.47] \\
\addlinespace[2pt]
Blur+JPEG & 1.26 [1.14, 1.39] & BSRNet & 0.01 [$-$0.02, 0.05] & 0.29 [0.24, 0.34] \\
Blur+noise & 1.66 [1.49, 1.84] & CDFormer (aniso.) & $-$0.10 [$-$0.14, $-$0.05] & 0.13 [0.10, 0.15] \\
Blur+n.+JPEG & 0.92 [0.81, 1.03] & BSRNet & 0.03 [$-$0.00, 0.07] & 0.26 [0.21, 0.32] \\
\addlinespace[2pt]
Adobe & 2.07 [1.93, 2.21] & CDFormer (iso.) & $-$0.38 [$-$0.46, $-$0.31] & 0.37 [0.33, 0.42] \\
Wrong matrix & 2.10 [1.92, 2.29] & CDFormer (aniso.) & 0.23 [0.18, 0.28] & 0.36 [0.31, 0.41] \\
S-curve & 4.03 [3.78, 4.28] & CDFormer (iso.) & 3.85 [3.60, 4.11] & 0.46 [0.41, 0.51] \\
White balance & $-$0.99 [$-$1.14, $-$0.86] & CDFormer (iso.) & $-$1.07 [$-$1.21, $-$0.94] & 0.37 [0.31, 0.44] \\
\bottomrule
\end{tabular}

%% file: app/appC_eq.tex
\begin{tabular}{@{}l ccc@{}}
\toprule
Pipeline & LLM's edit & Fixed recipe, scaled & Fixed recipe, full \\
\midrule
Anisotropic & 0.99 (0.20) & 0.27 (0.17) & 0.85 (0.72) \\
Disk & 1.74 (0.62) & 0.52 (0.62) & 1.59 (0.74) \\
Double image & 4.44 (0.33) & 0.66 (0.28) & 4.34 (0.97) \\
Blur+JPEG & 1.24 (0.21) & 0.24 (0.09) & 1.01 (0.83) \\
Blur+noise & 1.66 (0.12) & 0.32 (0.08) & 1.46 (0.74) \\
Blur+n.+JPEG & 0.91 (0.29) & 0.17 (0.12) & 0.76 (0.85) \\
Adobe & 2.11 (0.43) & 0.47 (0.71) & 2.21 (0.60) \\
Wrong matrix & 1.75 (0.31) & 0.13 (0.15) & 1.70 (0.74) \\
S-curve & 3.65 (0.55) & 0.25 (0.17) & 4.56 (1.00) \\
White balance & $-$0.13 (0.29) & 0.09 (0.15) & $-$1.32 (0.95) \\
\bottomrule
\end{tabular}

%% file: app/appD_srtta.tex
\begin{tabular}{@{}l cccc@{}}
\toprule
 & \multicolumn{2}{c}{20 images} & \multicolumn{2}{c}{Online} \\
\cmidrule(lr){2-3}\cmidrule(lr){4-5}
Pipeline & EDSR & RRDB & EDSR & RRDB \\
\midrule
Anisotropic & 0.14 (0.10) & 0.08 (0.30) & $-$0.10 (0.28) & $-$0.13 (0.36) \\
Disk & 0.22 (0.09) & 0.19 (0.21) & 0.24 (1.12) & 0.12 (0.90) \\
Double image & $-$0.02 (0.02) & $-$0.09 (0.03) & 0.32 (0.82) & 0.26 (0.80) \\
Blur+JPEG & 0.50 (0.95) & 0.72 (1.08) & 0.60 (2.22) & 0.81 (2.19) \\
Blur+noise & 0.04 (0.81) & $-$0.13 (0.87) & $-$0.09 (2.43) & 0.12 (2.29) \\
Blur+n.+JPEG & $-$0.05 (1.49) & $-$0.14 (2.17) & 0.01 (2.97) & 0.30 (2.75) \\
Adobe & 0.47 (0.86) & 0.62 (1.08) & 0.53 (2.36) & 0.67 (1.76) \\
Wrong matrix & 0.29 (0.39) & 0.30 (0.82) & 0.21 (1.98) & 0.21 (0.93) \\
S-curve & $-$0.29 (0.58) & $-$0.46 (0.94) & $-$0.05 (2.35) & $-$0.16 (1.80) \\
White balance & 0.01 (0.08) & $-$0.02 (0.14) & $-$0.21 (0.39) & $-$0.18 (0.49) \\
\bottomrule
\end{tabular}

%% file: app/appD_bsrft.tex
\begin{tabular}{@{}l c c c c@{}}
\toprule
Pipeline & BSRNet & BSRNet, fine-tuned (self) & BSRNet, fine-tuned (mixed) & Ours \\
\midrule
Anisotropic & $-$0.27 (2.52) & $-$0.72 (2.50) & $-$0.47 (1.84) & \textbf{1.05} (0.25) \\
Disk & 0.39 (2.52) & $-$0.15 (2.48) & $-$0.07 (1.84) & \textbf{1.49} (0.49) \\
Double image & 1.20 (2.52) & 0.61 (2.54) & 0.69 (1.83) & \textbf{4.02} (0.42) \\
\addlinespace[2pt]
Blur+JPEG & 1.25 (2.52) & $-$0.08 (2.92) & 0.05 (1.94) & \textbf{1.26} (0.29) \\
Blur+noise & 0.89 (2.52) & $-$0.38 (2.55) & $-$0.61 (1.82) & \textbf{1.66} (0.13) \\
Blur+n.+JPEG & 0.88 (2.52) & $-$0.24 (2.88) & $-$0.07 (1.92) & \textbf{0.92} (0.26) \\
\addlinespace[2pt]
Adobe & 1.49 (2.52) & 0.05 (2.41) & $-$0.01 (1.78) & \textbf{2.07} (0.37) \\
Wrong matrix & 0.77 (2.52) & $-$0.15 (2.41) & $-$0.16 (1.80) & \textbf{2.10} (0.36) \\
S-curve & $-$0.38 (2.52) & $-$0.06 (2.30) & $-$0.04 (1.77) & \textbf{4.03} (0.46) \\
White balance & $-$0.90 (2.52) & $-$1.20 (2.66) & \textbf{$-$0.79} (1.83) & $-$0.99 (0.37) \\
\bottomrule
\end{tabular}

%% file: app/appD_kernel.tex
\begin{tabular}{@{}l ccc@{}}
\toprule
Pipeline & DCLS kernel (iso.) & DCLS kernel (aniso.) & Our $S$ \\
\midrule
Anisotropic & $-$0.04 & 0.33 & 0.98 \\
Disk & 0.69 & 0.70 & 1.32 \\
Double image & 0.05 & 0.37 & 3.93 \\
Blur+JPEG & $-$0.20 & $-$0.04 & 1.08 \\
Blur+noise & 0.05 & 0.16 & 1.55 \\
Blur+n.+JPEG & $-$0.12 & $-$0.03 & 0.78 \\
Adobe & 2.29 & 2.11 & 1.87 \\
Wrong matrix & 0.77 & 1.57 & 2.01 \\
S-curve & $-$0.01 & 0.01 & 4.54 \\
White balance & $-$0.07 & $-$0.13 & $-$2.08 \\
\bottomrule
\end{tabular}

%% file: tab4.tex
\begin{tabular}{@{}lcccc@{}}
\toprule
Pipeline & No forward & With forward & Diff. & Self-s. \\
\midrule
Anisotropic & 0.43 (0.11) & 0.99, \textbf{1.12} & $+$0.56 & $-$0.24 \\
Disk & 0.77 (0.12) & 1.74, 0.95, \textbf{1.79} & $+$0.18 & 0.01 \\
Double image & 1.23 (0.21) & 4.42, 3.20, \textbf{4.44} & $+$1.97 & 0.34 \\
\addlinespace[2pt]
Blur+JPEG & 0.67 (0.21) & \textbf{1.32}, 1.24, 1.23 & $+$0.56 & $-$0.21 \\
Blur+noise & 1.16 (0.16) & \textbf{1.66}, \textbf{1.66}, \textbf{1.66} & $+$0.49 & $-$0.80 \\
Blur+n.+JPEG & $-$1.21 (0.30) & \textbf{0.93}, 0.91 & $+$2.12 & $-$0.22 \\
\addlinespace[2pt]
Adobe & 1.91 (0.16) & 2.03, \textbf{2.11} & $+$0.12 & 0.02 \\
Wrong matrix & 1.34 (0.29) & 2.26, \textbf{2.29}, 1.75 & $+$0.41 & $-$0.05 \\
S-curve & 3.78 (0.17) & 3.65, \textbf{5.12}, 3.32 & $-$0.46 & $-$0.01 \\
White balance & \textbf{0.19} (0.20) & $-$0.13, $-$1.86 & $-$2.05 & $-$0.40 \\
\bottomrule
\end{tabular}

%% file: app/appE_lum.tex
\begin{tabular}{@{}l c l c c c c c c@{}}
\toprule
 & Unedited & \multicolumn{2}{c}{Best blind network} & Self-sup. & True pipeline & \multicolumn{3}{c}{Ours (LLM-written $S$, $E$, $C$)} \\
\cmidrule(lr){3-4}\cmidrule(lr){7-9}
Pipeline & PSNR-Y & network & gain & fine-tuning & + fixed recipe & session 1 & session 2 & mean \\
\midrule
Demosaicing & 22.86 & Real-ESRNet & 1.34 (2.60) & $-$0.04 (0.78) & 3.10 (0.60) & 3.21 (0.25) & 3.12 (0.15) & \textbf{3.17} (0.20) \\
Lateral CA & 23.84 & CDFormer (iso.) & 1.00 (0.11) & $-$0.02 (0.78) & 2.72 (0.76) & 2.69 (0.43) & 2.86 (0.31) & \textbf{2.78} (0.37) \\
Vignetting & 23.66 & CDFormer (iso.) & 0.52 (0.11) & $-$0.12 (0.85) & 1.48 (0.56) & 0.23 (1.19) & 1.05 (0.60) & \textbf{0.64} (0.89) \\
\bottomrule
\end{tabular}